\documentclass[10pt,twocolumn,letterpaper]{article}

\usepackage[pagenumbers]{plid} %

\usepackage{multirow}
\usepackage{booktabs}
\usepackage{graphicx}
\usepackage{url}
\usepackage{makecell}
\usepackage{enumitem}
\usepackage{adjustbox}
\usepackage{wrapfig}
\usepackage{array}
\usepackage{tabularx}
\usepackage{pifont}
\usepackage{lipsum}
\usepackage{caption}

\newcommand{\TableFont}{\fontsize{7.12}{8.5}\selectfont}

\usepackage{microtype}
\AddToHook{env/figure/begin}{\microtypesetup{activate=false}}
\AddToHook{env/figure*/begin}{\microtypesetup{activate=false}}
\AddToHook{env/table/begin}{\microtypesetup{activate=false}}
\AddToHook{env/table*/begin}{\microtypesetup{activate=false}}

\makeatletter
\renewcommand{\paragraph}{\@startsection{paragraph}{4}{\z@}
  {5pt}{-1em}{\normalfont\normalsize\bfseries}}
\makeatother

\makeatletter
\renewcommand{\plidsection}{\@startsection{section}{1}{\z@}
  {-4pt plus -1pt minus -1pt}{2pt}{\large\bf}}
\renewcommand{\plidsubsection}{\@startsection{subsection}{2}{\z@}
  {-4pt plus -1pt minus -1pt}{1pt}{\elvbf}}
\renewcommand{\paragraph}{\@startsection{paragraph}{4}{\z@}
  {2pt}{-1em}{\normalfont\normalsize\bfseries}}
\patchcmd{\@maketitle}{\vskip .375in}{\vskip 7.10125pt}{}{}
\patchcmd{\@maketitle}{\vspace*{12pt}}{\vspace*{-4.02pt}}{}{}
\patchcmd{\@maketitle}{\vspace*{24pt}}{\vspace*{4pt}}{}{}
\makeatother

\definecolor{linkblue}{rgb}{0.21,0.49,0.74}
\usepackage[pagebackref,breaklinks,colorlinks,allcolors=linkblue]{hyperref}

\title{PLID: Pixel–Latent Integration for High-Fidelity Image Motion Deblurring \\ with One-Step Diffusion}

\author{%
Tianchen Wang\textsuperscript{1,}\thanks{Equal contribution.}\quad
Xiaoyang Liu\textsuperscript{1,*}\quad
Zheng Chen\textsuperscript{1,*}\quad
Zihang Xu\textsuperscript{1}\quad
Yuqian Zhang\textsuperscript{2}\\
Yang Lu\textsuperscript{2}\quad
Chaoyu Feng\textsuperscript{2}\quad
Dongqing Zou\textsuperscript{2}\quad
Yulun Zhang\textsuperscript{1,}\thanks{Corresponding author: Yulun Zhang, yulun100@gmail.com}\\
\textsuperscript{1}Shanghai Jiao Tong University\quad
\textsuperscript{2}Xiaomi Corporation
}

\begin{document}
\microtypesetup{activate=false}
\maketitle
\microtypesetup{activate=true}
\setlength{\abovedisplayskip}{3pt plus 1pt minus 1pt}
\setlength{\belowdisplayskip}{3pt plus 1pt minus 1pt}
\setlength{\abovedisplayshortskip}{2pt plus 1pt}
\setlength{\belowdisplayshortskip}{3pt plus 1pt minus 1pt}
\clubpenalty=10000
\widowpenalty=10000
\postdisplaypenalty=1000

\begin{abstract}
\par
\vspace{-10pt}
\noindent
Large-scale pretrained generative models offer rich image priors for motion deblurring, yet faithfully reconstructing the underlying sharp image remains challenging. Coarse semantic conditioning can leave local structures under-constrained, while latent compression can weaken the spatial information required for accurate pixel reconstruction. We propose PLID, a one-step deblurring framework that combines structurally guided latent restoration with pixel-level residual refinement. Built upon a pretrained multimodal diffusion transformer, PLID introduces DINO-based Structural Guidance (DSG), which predicts sharp-image DINO features from blurry observations to provide target-aligned semantic and structural guidance for latent restoration. Conditioned on the restored latent, our Latent-Conditioned Patch-to-Pixel Refinement (LPPR) module takes the original blurry image as input and predicts an RGB residual to refine the decoded reconstruction. Its patch-to-pixel refinement combines regional blur context with spatially aligned pixel-wise corrections, enabling efficient fine-detail recovery at the original image resolution. Experiments show that PLID outperforms all evaluated pretrained diffusion baselines on full-reference metrics, while matching or surpassing other state-of-the-art restoration methods in perceptual quality and maintaining low inference latency. 

\par
\end{abstract}

\begin{figure}[t]
  \centering
  \includegraphics[width=\columnwidth]{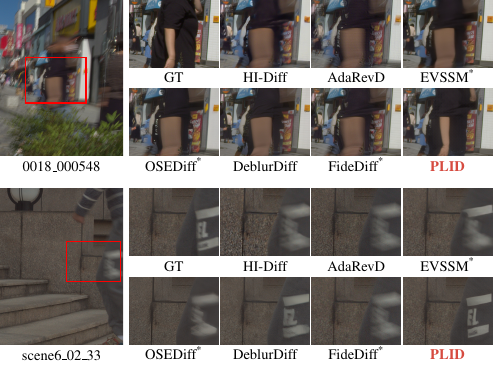}
  \captionsetup{position=bottom,skip=0pt}
  \caption{Visual comparison on real-world motion blur from RSBlur and ReLoBlur. PLID recovers sharper structures and finer details than competing methods. Zoom in for best viewing.}
  \label{fig:reloblur_teaser}
  \vspace{-7pt}
\end{figure}
\vspace{-15pt}
\section{Introduction}
\label{sec:introduction}
\label{sec:intro}
\vspace{-1pt}
Image motion deblurring aims to recover sharp images degraded by camera or object motion during exposure. Motion blur obscures fine details and introduces ambiguity into their recovery. High-fidelity restoration requires reconstructing these details while preserving the content and spatial structure of the underlying scene. CNNs, transformers and state-space models have substantially advanced image deblurring~\cite{nah2017deep,tao2018scale,zamir2022restormer,kong2025evssm}. However, they can still produce overly smooth reconstructions where fine details are difficult to infer from the blurred input. Furthermore, collecting high-quality, accurately aligned blur--sharp pairs across diverse real-world imaging conditions is challenging; limited training coverage and discrepancies between synthetic and real blur can hinder generalization to complex real-world imaging conditions~\cite{zhang2020realistic,rim2022realistic}.

Diffusion-based approaches have advanced image deblurring by incorporating learned image priors, with recent methods exploiting large-scale pretrained generative models to recover natural structures and textures~\cite{kong2025deblurdiff,liu2025osdd,liu2026fidediff}. Advances in diffusion transformers (DiTs)~\cite{peebles2023scalable} and multimodal DiTs (MMDiTs)~\cite{esser2024scaling} provide scalable backbones and flexible conditioning mechanisms, supporting restoration frameworks that combine visual and textual guidance~\cite{kong2025dpir}. Nevertheless, rich generative priors do not by themselves ensure fidelity to the underlying scene~\cite{guo2024refir}. When ambiguity arises in blurred regions, these priors may favor perceptual plausibility over faithful recovery and synthesize inaccurate local details. Their effectiveness for motion deblurring therefore depends on how precisely they are conditioned on the content and spatial evidence in the degraded input.

More specifically, high-fidelity motion deblurring with latent generative priors faces three key challenges. First, coarse semantic guidance inherently provides limited structural constraints. Text prompts often under-specify boundaries, local geometry, and spatial relationships~\cite{kong2025dpir}, capturing global semantics while leaving fine scene layouts under-constrained.  Second, latent compression can limit pixel-level fidelity. Although higher-capacity latent representations notably improve autoencoder reconstruction~\cite{esser2024scaling}, encoding may still attenuate subtle yet important spatial and blur-related cues. Even accurate latent restoration may yield imperfect image reconstructions after decoding~\cite{rombach2022latent,liu2025osdd}. Third, fidelity and inference efficiency remain difficult to balance. Multi-step approaches such as DeblurDiff~\cite{kong2025deblurdiff} require repeated backbone evaluations during inference without necessarily achieving faithful scene reconstruction. FideDiff~\cite{liu2026fidediff} explicitly targets high-fidelity single-step deblurring, yet additionally upsamples the input to mitigate autoencoding losses, thereby increasing computation throughout the restoration pipeline. Simultaneously improving fidelity while limiting the need for extra sampling or input upsampling therefore remains challenging.

\begin{samepage}
To address these challenges, we propose PLID, an efficient one-step diffusion framework for high-fidelity motion deblurring built upon a pretrained MMDiT~\cite{bfl2026flux2klein}. PLID combines structurally guided latent restoration with pixel-level residual refinement, complementing pretrained generative priors with image-specific visual guidance and spatial evidence from the original blurry input.

\par\end{samepage}

\suppressfloats[t]
\begin{figure}[t]
  \centering
  \includegraphics[width=\linewidth]{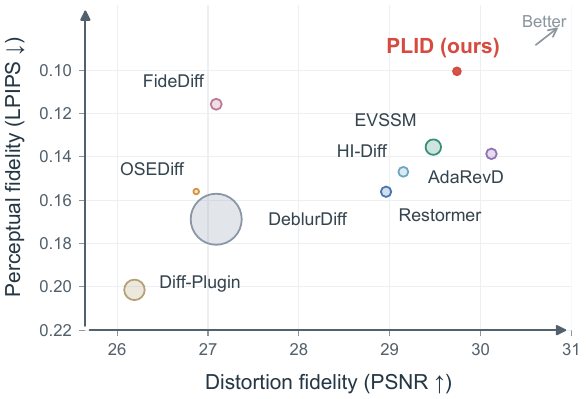}
  \captionsetup{position=bottom,skip=4pt}
  \caption{Perception--distortion trade-off on the real-world dataset~\cite{rim2020realworld}, measured by PSNR ($\uparrow$) and LPIPS ($\downarrow$). Larger bubbles indicate longer inference times.}
  \label{fig:realblurj_bubble}
  \par\vspace{-4pt}
\end{figure}

Concretely, we introduce DINO-based Structural Guidance (DSG) to predict sharp-image DINOv3 features~\cite{simeoni2025dinov3} from blurry observations and supply them as visual prompts, providing image-specific semantic and structural guidance for latent restoration. For pixel-level refinement, we propose the Latent-Conditioned Patch-to-Pixel Refinement (LPPR) module. Conditioned on the restored latent, LPPR uses patch-level context from the original blurry image to model regional blur and guide spatially aligned pixel-wise corrections. These corrections form an RGB residual that is added to the decoded reconstruction, enabling efficient fine-detail recovery at the original image resolution.

Extensive experiments show that PLID achieves low inference latency while outperforming all evaluated pretrained diffusion baselines on full-reference metrics and in qualitative comparisons. It also demonstrates strong generalization and a favorable perception--distortion trade-off. As illustrated in Figs.~\ref{fig:reloblur_teaser} and~\ref{fig:realblurj_bubble}, PLID recovers visibly clearer local details while simultaneously maintaining strong perceptual quality and competitive distortion fidelity.

Our contributions are summarized as follows:
\begin{itemize}
    \item We propose PLID, an efficient one-step diffusion framework that combines structurally guided latent restoration with full-resolution pixel refinement for high-fidelity image motion deblurring.

    \item We introduce DSG, which predicts sharp-image DINO features from blurry observations to provide target-aligned semantic and structural guidance for latent restoration.

    \item We develop LPPR, combining regional blur context with spatially aligned pixel-wise corrections to improve reconstruction fidelity for fine structures and local image details.
    \item We demonstrate that PLID outperforms all evaluated pretrained diffusion baselines on fidelity metrics and in perceptual quality, while achieving a favorable perception--distortion trade-off at low inference latency.
\end{itemize}

\begin{figure*}[!t]
  \centering
  \includegraphics[width=\textwidth]{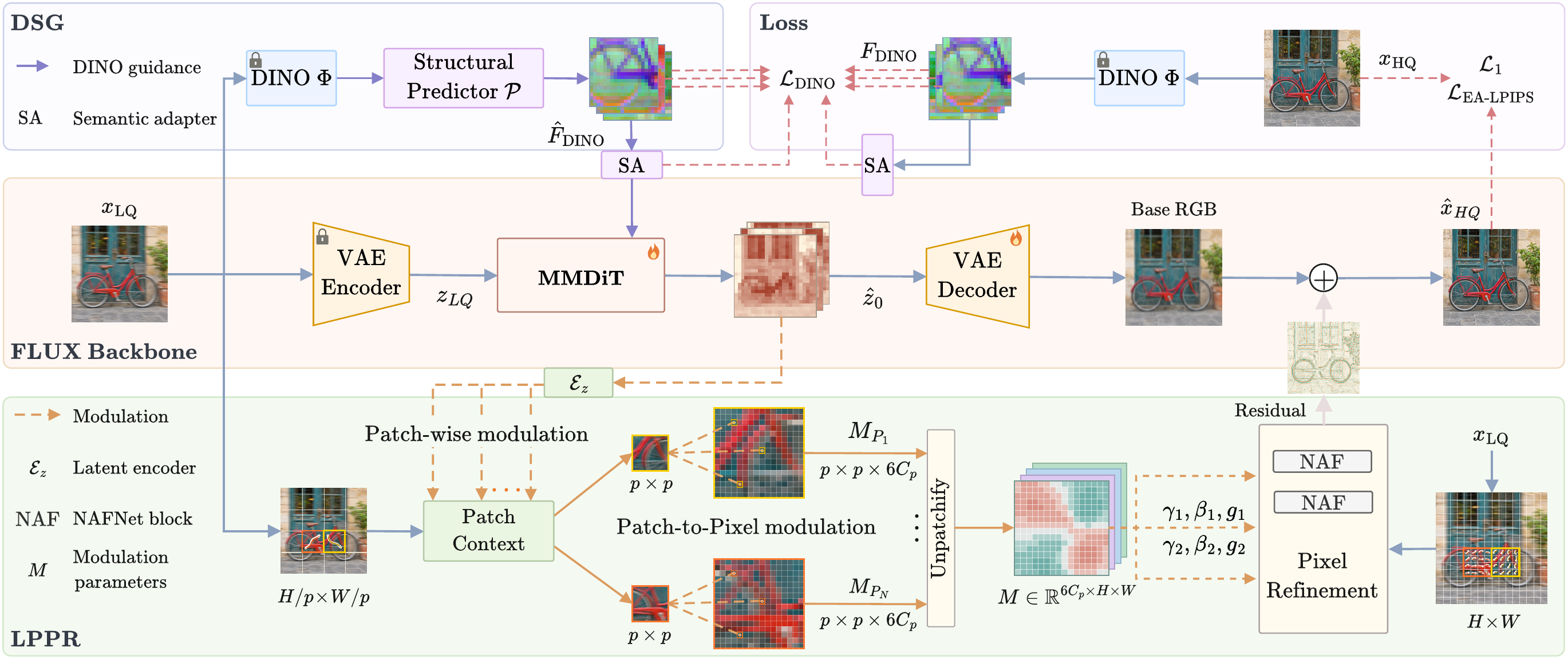}
  \vspace{-4mm}
  \caption{
  Overview of PLID for one-step motion deblurring.
  DINO-based Structural Guidance (DSG) guides latent restoration using image-specific semantic and structural cues.
  Latent-conditioned Patch-to-Pixel Refinement (LPPR) leverages restored latents and the blurry input to predict an RGB residual, refining the decoded reconstruction.
  }  
\label{fig:architecture}
\vspace{-3pt}
\end{figure*}

\vspace{-4pt}
\section{Related Work}
\subsection{Image Motion Deblurring Methods}

Early deblurring methods regularized kernel estimation and reconstruction with handcrafted priors, including total variation~\cite{chan1998total}, hyper-Laplacian distributions~\cite{krishnan2009fast}, sparse gradients~\cite{shan2008high,xu2013unnatural}, and dark-channel statistics~\cite{pan2016blind}. However, spatially varying blur remained challenging.\ CNNs adopted multi-scale processing~\cite{nah2017deep,tao2018scale}, progressive and multi-input multi-output designs~\cite{zamir2021multistage,cho2021rethinking}, and adversarial learning~\cite{kupyn2018deblurgan,kupyn2019deblurganv2}. NAFNet~\cite{chen2022simple} simplified convolutional blocks. Transformers like Restormer~\cite{zamir2022restormer} and Uformer~\cite{wang2022uformer} capture long-range dependencies via efficient attention. Stripformer~\cite{tsai2022stripformer} models directional features, while FFTformer~\cite{kong2023fftformer} and Freqformer~\cite{liu2026freqformer} exploit frequency information. Other methods employ motion-aware designs~\cite{fang2023ufpnet,liu2024misc} or adaptive computation~\cite{mao2024adarevd}. Blur ambiguity and degradation mismatch still hinder fidelity and generalization~\cite{ren2023multiscale}.

\subsection{Diffusion Models}

\setlength{\parfillskip}{0pt plus 0.4\linewidth}
Diffusion models~\cite{ho2020denoising,rombach2022latent} have advanced visual generation and provide effective priors for restoration~\cite{saharia2022palette,lin2024diffbir}, including image super-resolution~\cite{saharia2023sr3,yue2023resshift,wang2024stablesr,wu2024seesr,wang2024sinsr, xu2026prism} and motion deblurring~\cite{liu2025osdd,cheng2025uiddiff}. OSEDiff~\cite{wu2024osediff} adapts generative priors for efficient single-step inference, while FaithDiff~\cite{chen2025faithdiff} emphasizes structural fidelity.

For deblurring, stochastic refinement~\cite{whang2022deblurring} and multiscale structural guidance~\cite{ren2023multiscale} aid fine detail synthesis, while DiffIR~\cite{xia2023diffir} and HI-Diff~\cite{chen2023hidiff} generate compact prior representations. Diff-Plugin~\cite{liu2024diffplugin} provides lightweight task-specific guidance, whereas UID-Diff~\cite{cheng2025uiddiff} and TP-Diff~\cite{liu2025tpdiff} directly leverage unpaired training data. More recently, DeblurDiff~\cite{kong2025deblurdiff} predicts spatially varying latent blur kernels, BlurDM~\cite{he2025blurdm} models the blur formation, and FideDiff~\cite{liu2026fidediff} uses blur-trajectory consistency for efficient one-step deblurring. Despite these notable gains, faithful deblurring still requires precise input-specific geometric consistency.

\subsection{Pixel-Space Reconstruction}
Autoencoding enables efficient latent diffusion but can compromise fine spatial details~\cite{rombach2022latent}, motivating pixel-space modeling. For example, PixelFlow~\cite{chen2025pixelflow} adopts cascade flow modeling, while PixelDiT~\cite{yu2026pixeldit} combines patch- and pixel-level representations. For restoration, PixRestore~\cite{sun2026pixrestore} employs a VAE-free pixel diffusion transformer, while PixelIR~\cite{qiao2026pixelir} separates faithful reconstruction from perceptual residual synthesis. Among latent-based methods, PASD~\cite{yang2024pasd} incorporates pixel-aware conditioning, PiD~\cite{lu2026pid} performs latent-conditioned pixel diffusion decoding, and PGSR~\cite{shi2026pgsr} leverages observation-derived pixel features for restoration and decoding. Our PLID pairs pretrained latent restoration with a latent-conditioned pixel branch directly accessing the original-resolution input.

\vspace{-2pt}
\section{Method}
\subsection{Preliminary}
\paragraph{Diffusion Models and Rectified Flow.}
Diffusion models learn to reverse a progressive noising process~\cite{ho2020denoising}, enabling stochastic or deterministic sampling~\cite{song2021score}. Latent diffusion uses compact representations $z_0=\mathcal{E}(x_0)$, with encoder $\mathcal{E}$ and decoder $\mathcal{D}$ from a pretrained autoencoder~\cite{rombach2022latent}.

Rectified flow~\cite{liu2023rectified,esser2024scaling} linearly interpolates between clean latents $z_0$ and independent Gaussian noise $\epsilon\sim\mathcal{N}(0,I)$:
\begin{equation}
  z_t = (1-t)z_0+t\epsilon,\qquad
  u_t = \frac{\mathrm{d}z_t}{\mathrm{d}t}=\epsilon-z_0.
  \label{eq:rectified_path}
\end{equation}
Here, $t\in[0,1]$, with $t=0$ for data and $t=1$ for noise. Given conditioning information $c$ (e.g., text or images), a network $v_\theta(z_t,t,c)$ learns to regress the target velocity $u_t$ through flow matching~\cite{lipman2023flow} with the squared-error objective:
\begin{equation}
  \mathcal{L}_{\mathrm{FM}}
  = \mathbb{E}_{t\sim\mathcal{U}[0,1],\,z_0,\epsilon,c}
  \left[\left\lVert v_\theta(z_t,t,c)-u_t\right\rVert_2^2\right].
  \label{eq:flow_matching_loss}
\end{equation}
Sampling integrates backward from $t=1$ to $0$ via either a reverse-time SDE~\cite{song2021score} or the learned probability flow ODE:
\begin{equation}
  \frac{\mathrm{d}z_t}{\mathrm{d}t}=v_\theta(z_t,t,c).
  \label{eq:flow_ode}
\end{equation}
For a state $z_\tau$ at time $\tau\in(0,1]$, one deterministic Euler step to $t=0$ gives a first-order clean-latent estimate $\hat{z}_0$ and its decoded image $\hat{x}_0$:
\begin{equation}
  \hat{z}_0 = z_\tau-\tau\,v_\theta(z_\tau,\tau,c),\qquad
  \hat{x}_0 = \mathcal{D}(\hat{z}_0).
  \label{eq:one_step_decode}
\end{equation}

\begin{figure*}[!t]
    \centering
    \includegraphics[width=\textwidth]{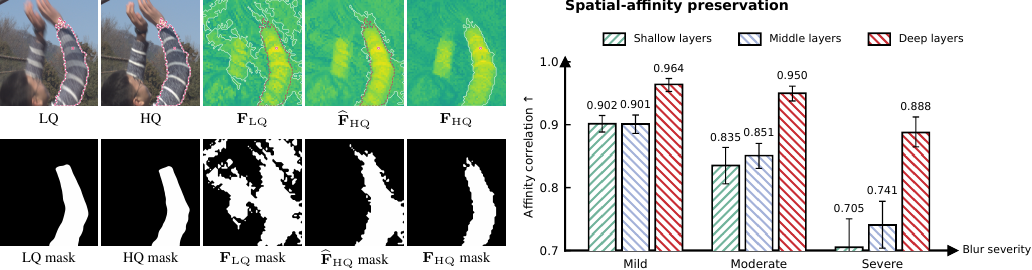}

    \captionsetup{
        position=bottom,
        skip=3pt,
        justification=justified,
        singlelinecheck=false
    }
    \caption{
        Visual and quantitative motivation for DINO-based Structural Guidance (DSG).
        \textbf{Left:} DINO affinity maps
        $\mathbf{F}_{\mathrm{LQ}}$,
        $\widehat{\mathbf{F}}_{\mathrm{HQ}}$, and
        $\mathbf{F}_{\mathrm{HQ}}$
        correspond to blurry, predicted sharp, and ground-truth sharp features, respectively.
        Binary masks highlight the recovered object structures.
        \textbf{Right:} Spatial-affinity preservation on RSBlur across blur severities,
        measured by Pearson correlation between patch-wise cosine-similarity matrices
        of blurry and sharp images.
        Shallow, middle, and deep denote DINO layers 3, 6, and 12, respectively.
        Deeper layers better preserve structural relationships under severe blur.
    }
    \label{fig:dino_affinity}
    \vspace{-3pt}
\end{figure*}

\vspace{-3pt}
\subsection{Overall Framework}
\label{sec:overall_framework}

Built on distilled FLUX.2-klein~\cite{bfl2026flux2klein}, PLID combines DINO-based Structural Guidance (DSG) and Latent-Conditioned Patch-to-Pixel Refinement (LPPR), as in Fig.~\ref{fig:architecture}. DSG enhances latent restoration with image-specific structural guidance, while LPPR performs full-resolution pixel refinement to improve reconstruction fidelity.

Given a blurred input $x_{\mathrm{LQ}}$, the frozen VAE encoder $\mathcal{E}$~\cite{rombach2022latent} produces $z_{\mathrm{LQ}}=\mathcal{E}(x_{\mathrm{LQ}})$. To reduce structural ambiguity introduced by motion blur, DSG leverages DINOv3~\cite{simeoni2025dinov3} to derive structural conditioning $c$ that guides the pretrained MMDiT backbone $G$~\cite{esser2024scaling}. Starting from the encoded blurry latent $z_{\mathrm{LQ}}$, $G$ predicts a velocity field for latent restoration via a single Euler step with restoration timestep $\tau$:
\begin{equation}
    \hat{z}_0 = z_{\mathrm{LQ}} -
    \tau G(z_{\mathrm{LQ}}, \tau, c).
    \label{eq:latent_restoration}
\end{equation}

Inspired by latent-conditioned pixel decoding in PiD~\cite{lu2026pid}, LPPR introduces a complementary full-resolution refinement pathway. It first combines restored latent information with regional blur context through Patch Context modeling, then guides Pixel Refinement with spatially aligned modulation to recover pixel-level details. Its RGB residual is added to the output of the VAE decoder $\mathcal{D}$:
\begin{equation}
    \hat{x}_{\mathrm{HQ}} =
    \mathcal{D}(\hat{z}_0)
    + \operatorname{LPPR}(x_{\mathrm{LQ}},\hat{z}_0).
    \label{eq:overall_reconstruction}
\end{equation}

\subsection{DINO-based Structural Guidance}
\label{sec:dino_guidance}

A key challenge in high-fidelity motion deblurring is to provide structural guidance that preserves image-specific spatial relationships.
Existing methods use CLIP features~\cite{luo2024daclip}, VLM-generated captions~\cite{yu2024supir}, degradation-aware prompts~\cite{wu2024seesr}, pretrained visual priors~\cite{zhang2024distilling}, and caption-free semantic alignment~\cite{fei2026lucidflux} to guide restoration.
When guidance is predominantly global, object boundaries and local spatial relationships can remain under-constrained.
This motivates spatially distributed, image-specific features for latent restoration under spatially varying motion blur.

\paragraph{Structural conditioning.}
We adopt DINOv3~\cite{simeoni2025dinov3} to extract dense visual features containing semantic and spatial information.
As shown in \cref{fig:dino_affinity} (right), deeper DINO layers exhibit higher LQ--HQ spatial-affinity correlations across blur severities.
Nevertheless, LQ affinity maps remain noisier and show more fragmented object boundaries than their HQ counterparts (\cref{fig:dino_affinity}, left).
We therefore predict HQ-aligned features from blurry observations to refine these degraded representations.

Our DSG comprises a frozen DINOv3 ViT-B/16 feature extractor $\Phi$, a structural predictor $\mathcal{P}$, and a semantic adapter $\text{SA}$.
The extractor $\Phi$ normalizes and aggregates patch features from deep DINO layers, and $\mathcal{P}$ predicts residual corrections toward their HQ counterparts.
The predictor $\mathcal{P}$ consists of four Transformer blocks, each with multi-head self-attention for global interactions and a convolution-enhanced MLP with a $3\times3$ depthwise convolution for local spatial modeling.
The semantic adapter $\text{SA}$ maps the refined features to conditioning tokens through spatial pooling, linear projection, and gated scaling:
\begin{equation}
  \begin{aligned}
    F_{\mathrm{LQ}} &= \Phi(x_{\mathrm{LQ}}), \\
    \hat{F}_{\mathrm{HQ}} &= F_{\mathrm{LQ}} + \operatorname{Linear}\bigl[\operatorname{LN}(\mathcal{P}(F_{\mathrm{LQ}}))\bigr], \\
    c &= \text{SA}(\hat{F}_{\mathrm{HQ}})
    = \sigma(g)\,\operatorname{Proj}\bigl[\operatorname{Pool}(\hat{F}_{\mathrm{HQ}})\bigr].
  \end{aligned}
  \label{eq:semantic_conditioning}
\end{equation}

Here, $F_{\mathrm{LQ}}\in\mathbb{R}^{N_c\times768}$ contains $N_c$ aggregated patch features, and $\hat{F}_{\mathrm{HQ}}$ denotes their predicted HQ counterparts. $\operatorname{LN}$ denotes layer normalization. The sigmoid gate $\sigma(g)$, with a learnable scalar $g$, controls the conditioning strength. Spatial pooling controls the number of conditioning tokens, while the projection matches the feature dimension expected by the MMDiT text stream.
The resulting tokens replace the original Qwen3 embeddings in the MMDiT text stream, conditioning restoration on the refined DINO features.
As shown in \cref{fig:dino_affinity} (left), the predicted-feature affinity maps exhibit more coherent patterns and closer agreement with those of the HQ reference.

\paragraph{Two-stage structural adaptation.}
The first two stages of our training pipeline establish structural conditioning using HQ DINO features, then adapt latent restoration to features predicted from blurry observations.

In the first stage, we leverage paired HQ images to provide image-specific, spatially distributed structural guidance:
\begin{equation}
  F_{\mathrm{HQ}}=\Phi(x_{\mathrm{HQ}}),
  \qquad c_{\mathrm{HQ}}=\text{SA}(F_{\mathrm{HQ}}).
  \label{eq:sharp_semantic_conditioning}
\end{equation}
We jointly train $\text{SA}$ and LoRA parameters~\cite{hu2022lora} in the pretrained MMDiT under reconstruction supervision.
This allows the backbone to learn from HQ structural cues without feature-prediction errors.

In the second stage, the predicted condition $c$ replaces $c_{\mathrm{HQ}}$ as the backbone input, while HQ features remain alignment targets.
Feature prediction is supervised through condition-token alignment and patch-wise cosine similarity:
\begin{equation}
  \mathcal{L}_{\mathrm{DINO}}
  = \lVert c-c_{\mathrm{HQ}}\rVert_1
  + \frac{\lambda}{N_c}\sum_{i=1}^{N_c}
    \left(1-\frac{\hat{f}_i^{\top}f_i}
    {\lVert\hat{f}_i\rVert_2\,\lVert f_i\rVert_2}\right).
  \label{eq:dino_loss}
\end{equation}
Here, $\hat{f}_i$ and $f_i$ are the features at patch $i$ in $\hat{F}_{\mathrm{HQ}}$ and $F_{\mathrm{HQ}}$, respectively, and $\lambda$ weights the cosine term.
The $\ell_1$ term aligns conditioning tokens after SA, while the cosine term aligns patch-feature directions before SA.
Together, they align predicted and HQ representations at the feature and conditioning levels.
We freeze $\text{SA}$ and the first-stage LoRA parameters, and train $\mathcal{P}$ and an additional set of MMDiT LoRA parameters under alignment and reconstruction supervision.
The DINO encoder remains frozen throughout training, and inference requires only the LQ image.

\subsection{Latent-Conditioned Patch-to-Pixel Refinement}
\label{sec:pixel_refinement}
Even with DSG-guided latent restoration, VAE compression and decoding can still limit fine-detail recovery. We therefore introduce LPPR, a complementary full-resolution refinement pathway that combines restored latent guidance with spatial evidence from the original blurry observation to predict an RGB residual that refines the decoded reconstruction.

Predicting these residuals requires spatial context, since motion blur mixes information across neighboring locations. Local motion coherence and directional blur patterns provide useful regional cues~\cite{sun2015learning,tsai2022stripformer}, but modeling this context with global spatial self-attention is costly at full resolution~\cite{zamir2022restormer}. Moreover, similar blur patterns within a region do not imply identical corrections for individual pixels. LPPR therefore combines patch-level contextual modeling guided by the restored latent with spatially varying pixel-wise refinement.

\paragraph{Latent-conditioned patch context.}
To capture regional blur context at the restored latent's spatial resolution, we embed $x_{\mathrm{LQ}}$ using a $p\times p$ convolution with stride $p=16$, yielding non-overlapping patch tokens $H_0\in\mathbb{R}^{N\times D}$. Here, $H\times W$ is the input resolution, $N=HW/p^2$, and $D$ is the patch-feature dimension.

Since motion blur obscures sharp structures, patch representations derived solely from $x_{\mathrm{LQ}}$ may provide insufficient structural cues. Inspired by latent-conditioned pixel decoding in PiD~\cite{lu2026pid}, we incorporate the restored latent $\hat{z}_0$ into patch context through layer-wise gated fusion. 
Specifically, a latent feature encoder $\mathcal{E}_z$ extracts shared features, and layer-specific projections align them with the corresponding patch representations.
At fusion layer $i$:
\begin{equation}
  \begin{aligned}
    L_i &= \operatorname{Proj}_i\mathcal{E}_z(\hat{z}_0), \\
    g_i &= \sigma\left(
        \operatorname{Linear}_i\left(
            \operatorname{Concat}(H_i,L_i)
        \right)
    \right), \\
    \widetilde{H}_i &= H_i + g_i\odot L_i,
  \end{aligned}
  \label{eq:latent_patch_fusion}
\end{equation}
where $H_i$ and $\widetilde{H}_i$ denote the patch-context features before and after the $i$-th injection layer. 
The latent feature encoder $\mathcal{E}_z$ comprises a $3\times3$ convolution and two residual blocks with GroupNorm and SiLU activations. 
The learned gates control how much restored latent information is incorporated into each patch and channel, allowing the model to leverage structural guidance while retaining details from the blurred input.

\begin{table*}[!t]
  \centering
  \begingroup
  \TableFont
  \setlength{\tabcolsep}{4pt}
  \renewcommand{\arraystretch}{0.9}
  \setlength{\aboverulesep}{1pt}
  \setlength{\belowrulesep}{1pt}
  \captionsetup{position=top,skip=4pt}
  \caption{Quantitative comparisons on four datasets. \textcolor{red}{Red} and \textcolor{blue}{blue} indicate the best and second-best results among pretrained diffusion-based methods, respectively. $^{*}$ denotes methods trained on our mixed dataset for fair comparison.}  \label{tab:main_fr_nr}
  \begin{tabular*}{\textwidth}{@{\extracolsep{\fill}}ll|cccc|ccccc@{}}
  \toprule
  Dataset & Metrics
& Restormer~\cite{zamir2022restormer}
& HI-Diff~\cite{chen2023hidiff}
& AdaRevD~\cite{mao2024adarevd}
& EVSSM$^{*}$~\cite{kong2025evssm}
& Diff-Plugin~\cite{liu2024diffplugin}
& OSEDiff$^{*}$~\cite{wu2024osediff}
& DeblurDiff~\cite{kong2025deblurdiff}
& FideDiff$^{*}$~\cite{liu2026fidediff}
& \textbf{PLID} \\
\midrule
  \multirow{5}{*}{GoPro}
   & PSNR$\uparrow$ & 32.92 & 33.33 & 34.64 & 32.42 & 23.16 & 24.34 & 24.13 & \textcolor{blue}{27.52} & \textcolor{red}{30.22} \\
   & SSIM$\uparrow$ & 0.9611 & 0.9642 & 0.9716 & 0.9567 & 0.7764 & 0.8185 & 0.8078 & \textcolor{blue}{0.8467} & \textcolor{red}{0.9380} \\
   & LPIPS$\downarrow$ & 0.0841 & 0.0799 & 0.0712 & 0.0963 & 0.2333 & 0.1709 & 0.2233 & \textcolor{blue}{0.1034} & \textcolor{red}{0.0562} \\
   & DISTS$\downarrow$ & 0.0724 & 0.0710 & 0.0672 & 0.0733 & 0.1177 & 0.0814 & 0.1241 & \textcolor{blue}{0.0645} & \textcolor{red}{0.0498} \\
   & FID$\downarrow$ & 8.90 & 8.16 & 6.87 & 9.37 & 31.44 & 22.49 & 19.35 & \textcolor{blue}{12.41} & \textcolor{red}{6.75} \\
  \midrule
  \multirow{5}{*}{RealBlur-J}
   & PSNR$\uparrow$ & 28.96 & 29.15 & 30.12 & 29.48 & 26.19 & 26.87 & \textcolor{blue}{27.09} & \textcolor{blue}{27.09} & \textcolor{red}{29.74} \\
   & SSIM$\uparrow$ & 0.8786 & 0.8898 & 0.8945 & 0.8981 & 0.7806 & 0.7992 & 0.7910 & \textcolor{blue}{0.8231} & \textcolor{red}{0.8867} \\
   & LPIPS$\downarrow$ & 0.1561 & 0.1469 & 0.1386 & 0.1355 & 0.2014 & 0.1560 & 0.1688 & \textcolor{blue}{0.1157} & \textcolor{red}{0.1005} \\
   & DISTS$\downarrow$ & 0.1112 & 0.1050 & 0.1027 & 0.0979 & 0.1338 & 0.1028 & 0.1235 & \textcolor{blue}{0.0842} & \textcolor{red}{0.0767} \\
   & FID$\downarrow$ & 24.05 & 21.60 & 20.03 & 19.43 & 37.53 & 27.53 & 22.80 & \textcolor{blue}{19.15} & \textcolor{red}{15.69} \\
  \midrule
  \multirow{5}{*}{ReLoBlur}
   & PSNR$\uparrow$ & 33.37 & 32.47 & 31.73 & 33.57 & 28.22 & 29.96 & 29.47 & \textcolor{blue}{32.35} & \textcolor{red}{33.05} \\
   & SSIM$\uparrow$ & 0.9125 & 0.9034 & 0.9076 & 0.9227 & 0.7937 & 0.8203 & 0.7862 & \textcolor{blue}{0.8769} & \textcolor{red}{0.9057} \\
   & LPIPS$\downarrow$ & 0.1166 & 0.1465 & 0.1365 & 0.1234 & 0.2373 & 0.1767 & 0.2096 & \textcolor{blue}{0.1696} & \textcolor{red}{0.1151} \\
   & DISTS$\downarrow$ & 0.0577 & 0.0657 & 0.0588 & 0.0724 & 0.1104 & 0.0826 & 0.0967 & \textcolor{blue}{0.0762} & \textcolor{red}{0.0616} \\
   & FID$\downarrow$ & 24.38 & 27.38 & 22.69 & 17.93 & 39.86 & 35.06 & 28.42 & \textcolor{blue}{18.92} & \textcolor{red}{12.19} \\
  \midrule
  \multirow{5}{*}{RSBlur}
   & PSNR$\uparrow$ & 29.30 & 28.97 & 28.61 & 33.75 & 25.98 & 28.40 & 29.60 & \textcolor{blue}{30.34} & \textcolor{red}{31.85} \\
   & SSIM$\uparrow$ & 0.8647 & 0.8717 & 0.8296 & 0.9390 & 0.8185 & 0.8355 & 0.8544 & \textcolor{blue}{0.8737} & \textcolor{red}{0.8981} \\
   & LPIPS$\downarrow$ & 0.2475 & 0.2287 & 0.2480 & 0.2667 & 0.2936 & 0.2141 & 0.1619 & \textcolor{blue}{0.1500} & \textcolor{red}{0.0857} \\
   & DISTS$\downarrow$ & 0.1579 & 0.1397 & 0.1540 & 0.1343 & 0.1865 & 0.1092 & \textcolor{blue}{0.0833} & 0.1038 & \textcolor{red}{0.0825} \\
   & FID$\downarrow$ & 14.77 & 13.16 & 15.24 & 4.98 & 22.49 & 14.26 & 8.05 & \textcolor{blue}{7.65} & \textcolor{red}{4.81} \\
  \bottomrule
  \end{tabular*}
  \endgroup
\vspace{-1pt}
\end{table*}

\paragraph{Patch-guided pixel refinement.}
While patch context captures regional blur patterns, recovering fine structures requires pixel-specific corrections. We therefore introduce a full-resolution pixel stream, guided by the patch context features through spatially aligned modulation.

Each final patch token $h_j$ from $H_{\mathrm{final}}$ is linearly projected into $p^2$ position-specific conditioning vectors of dimension $6C_p$, where $C_p$ is the pixel-stream width. Reshaping and placing these vectors at their corresponding pixel locations yields a full-resolution conditioning map:
\begin{equation}
  \begin{aligned}
    & M_{P_j} = \operatorname{Reshape}
    \left(\operatorname{Linear}(h_j)\right),\\
    & M = \operatorname{Unpatchify}
    \left(\{M_{P_j}\}_{j=1}^{N}\right),
  \end{aligned}
  \label{eq:patch_to_pixel}
\end{equation}
where $H_{\mathrm{final}}$ contains the final patch-context features and $h_j$ is its $j$-th token. $M_{P_j}\in\mathbb{R}^{p\times p\times6C_p}$ and $M\in\mathbb{R}^{6C_p\times H\times W}$ are the patch-wise and full-resolution conditioning maps, respectively. Unpatchify restores the original spatial ordering, assigning each pixel its own conditioning vector while preserving regional context.
Each pixel thus receives a $6C_p$-dimensional descriptor that is subsequently transformed into block-specific modulation parameters.

The full-resolution pixel stream uses lightweight NAFNet blocks~\cite{chen2022simple} for local feature interactions. Inspired by adaLN-Zero~\cite{peebles2023scalable}, each block transforms the shared map $M$ through SiLU and a $1\times1$ convolution. This block-specific mapping produces two sets of spatially varying scale, shift, and gate parameters, one for each residual sublayer, with $C_p$ channels per parameter map. The pixel features are refined as
\begin{equation}
    x_{\ell+1} = \operatorname{NAFBlock}_{\ell}(x_{\ell};M),
    \label{eq:pixel_modulation}
\end{equation}
where $x_{\ell}\in\mathbb{R}^{C_p\times H\times W}$ denotes the full-resolution pixel features at the $\ell$-th block, initialized by $x_0$. By combining patch-guided modulation with local convolutional interactions, this design enables pixel-specific corrections while exchanging information across patch boundaries. Finally, a $3\times3$ convolution predicts the RGB residual $\operatorname{LPPR}(x_{\mathrm{LQ}},\hat{z}_0)$.

\paragraph{Fidelity decoder (FD).}
To further improve fidelity, we adapt the pretrained VAE decoder using LoRA~\cite{hu2022lora}. The adapted decoder $\mathcal{D}_{\psi}$ produces the base RGB reconstruction, which is refined by the LPPR residual. We jointly optimize LPPR and the decoder LoRA parameters using the image objective $\mathcal{L}_{\mathrm{img}}$ defined below, yielding
\begin{equation}
  \hat{x}_{\mathrm{HQ}}
  = \mathcal{D}_{\psi}(\hat{z}_0)
  + \operatorname{LPPR}(x_{\mathrm{LQ}},\hat{z}_0).
  \label{eq:pixel_refinement_output}
\end{equation}

\subsection{Training Pipeline}
\label{sec:training}
Our training has three stages. First, we train the semantic adapter and the first set of LoRA parameters in MMDiT $G$ using HQ DINO features, with the image objective
\begin{equation}
  \mathcal{L}_{\mathrm{img}}
  = \mathcal{L}_{1}(\hat{x}_{\mathrm{HQ}},x_{\mathrm{HQ}})
  +\lambda_{\mathrm{p}}\mathcal{L}_{\mathrm{EA\text{-}LPIPS}}.
  \label{eq:image_objective}
\end{equation}
Second, we freeze the semantic adapter and first-stage LoRA parameters, and train the predictor and additional LoRA in $G$ using LQ-predicted conditions and DINO alignment (Eq.~\ref{eq:dino_loss}):
\begin{equation}
  \mathcal{L}
  = \mathcal{L}_{1}(\hat{x}_{\mathrm{HQ}},x_{\mathrm{HQ}})
  +\lambda_{\mathrm{p}}\mathcal{L}_{\mathrm{EA\text{-}LPIPS}}
  +\lambda_{\mathrm{d}}\mathcal{L}_{\mathrm{DINO}}.
  \label{eq:training_objective}
\end{equation}
Following edge-aware supervision~\cite{wang2025osdface,liu2026fidediff}, we define
\begin{equation}
  \mathcal{L}_{\mathrm{EA\text{-}LPIPS}}
  = d(\hat{x}_{\mathrm{HQ}},x_{\mathrm{HQ}})
  +d\bigl(S(\hat{x}_{\mathrm{HQ}}),S(x_{\mathrm{HQ}})\bigr),
  \label{eq:perceptual_components}
\end{equation}
where $d$ is LPIPS~\cite{zhang2018unreasonable} and $S$ is a fixed Sobel operator.

Finally, we freeze the latent restoration pathway and jointly train LPPR and the VAE decoder LoRA parameters with $\mathcal{L}_{\mathrm{img}}$ to refine pixel details and the decoded RGB base.

\vspace{-4pt}
\section{Experiments}
\subsection{Experimental Settings}
\label{sec:experimental_settings}

\paragraph{Datasets.}
We train PLID on the RHM subset of MC-Blur~\cite{zhang2024mcblur}, GoPro~\cite{nah2017deep}, and RSBlur~\cite{rim2022realistic}. This mixture of three datasets exposes the model to diverse motion blur patterns and capture conditions during training. In total, our training pool contains 34,000 paired examples, including 16,000 RHM pairs, 10,000 pre-extracted GoPro crop pairs, and 8,000 RSBlur pairs. Specifically, RHM contributes 3,000, 3,000, and 10,000 pairs from its 250-, 500-, and 1,000-fps subsets, respectively. We sample paired random crops with a target spatial size of $512\times512$. For evaluation, we adopt GoPro, RealBlur-J~\cite{rim2020realworld}, ReLoBlur~\cite{li2023realworld}, and RSBlur as test benchmarks, comprising 1,111, 980, 395, and 3,360 image pairs, respectively. All benchmark evaluations are performed directly at the original image resolution.

\paragraph{Evaluation Metrics.}
We evaluate reconstruction fidelity using PSNR and SSIM~\cite{wang2004image}, and perceptual similarity using LPIPS~\cite{zhang2018unreasonable} and DISTS~\cite{ding2022image}. These four metrics compare each restored image with its corresponding ground truth. We additionally report FID~\cite{heusel2017gans} to measure the distributional discrepancy between restored and ground-truth image sets in the Inception feature space. Higher PSNR and SSIM and lower LPIPS, DISTS, and FID indicate better performance.

\paragraph{Implementation Details.}
Our method is implemented in PyTorch with distilled FLUX.2-klein-4B~\cite{bfl2026flux2klein} as the generative backbone and DINOv3 ViT-B/16~\cite{simeoni2025dinov3} as the structural encoder. We train on 4 NVIDIA A800 GPUs, each with 80~GB of memory, using mixed precision. We use AdamW~\cite{loshchilov2019decoupled} with a learning rate of $2\times10^{-4}$ and $(\beta_1,\beta_2)=(0.9,0.99)$. Stages I--III run for 40K, 30K, and 25K iterations, with per-GPU batch sizes of 4, 4, and 8, yielding global batch sizes of 16, 16, and 32, respectively. The VAE encoder and decoder remain frozen throughout DSG training (Stages I--II). Single-step restoration uses a fixed scheduler timestep of 500, corresponding to $\tau=0.5$. For loss weights: $\lambda_{\mathrm{p}}=1.0$ for EA-LPIPS in Stages I--II, reduced to $0.1$ in Stage III; $\lambda_{\mathrm{d}}=0.5$ for the DINO alignment loss in Stage II (Eq.~\ref{eq:training_objective}); and $\lambda=0.01$ for the cosine similarity term within $\mathcal{L}_{\mathrm{DINO}}$ (Eq.~\ref{eq:dino_loss}). Detailed discussion is in the supplementary material.

\begin{figure*}[!t]
  \centering
  \input{figures/fig5_include.tex}
  \par\vspace{-8pt}
\end{figure*}

\vspace{-4pt}
\subsection{Comparisons and Analysis}
\paragraph{Compared Methods.}
We compare PLID with eight methods in Table~\ref{tab:main_fr_nr}, grouped into (i) Transformer-based and state-space restoration models: Restormer~\cite{zamir2022restormer}, HI-Diff~\cite{chen2023hidiff}, AdaRevD~\cite{mao2024adarevd}, and EVSSM~\cite{kong2025evssm}; and (ii) pretrained diffusion-based methods: Diff-Plugin~\cite{liu2024diffplugin}, OSEDiff~\cite{wu2024osediff}, DeblurDiff~\cite{kong2025deblurdiff}, and FideDiff~\cite{liu2026fidediff}. For training data, all the transformer baselines are originally trained on GoPro; Diff-Plugin trains its deblurring plugin on GoPro, while FideDiff constructs an enlarged GoPro dataset for trajectory-consistency training. DeblurDiff combines MC-Blur, RSBlur, additional captured videos, and kernel-based blur synthesis. For a fair comparison, we retrain EVSSM, OSEDiff, and FideDiff (denoted by $^*$ in Table~\ref{tab:main_fr_nr}) on the same mixture of RHM, GoPro, and RSBlur datasets used by PLID. Since most of our training set is included as a subset within DeblurDiff's training corpus, we directly evaluate its publicly released model without additional fine-tuning.

\paragraph{Quantitative Results.}
As shown in Tab.~\ref{tab:main_fr_nr}, PLID establishes SOTA performance among the compared pretrained diffusion-based methods. Notably, under matched training data, PLID consistently outperforms FideDiff~\cite{liu2026fidediff} by clear margins in both reconstruction fidelity and perceptual quality, demonstrating that perceptual improvements need not come at the expense of pixel-level accuracy. Furthermore, these advantages extend to unseen benchmarks RealBlur-J and ReLoBlur, indicating strong generalization capability beyond the training distribution. More importantly, PLID achieves these results with single-step inference, highlighting its effectiveness without iterative diffusion sampling.

Beyond pretrained diffusion-based approaches, PLID also demonstrates clear perceptual advantages over dedicated Transformer-based and state-space restoration models. Specifically, it achieves superior LPIPS, DISTS, and FID scores in nearly all benchmark comparisons, reflecting its ability to reconstruct perceptually faithful image details. Meanwhile, PLID surpasses several established restoration methods in both PSNR and SSIM on challenging real-world benchmarks, demonstrating that its perceptual gains are accompanied by competitive pixel-level fidelity. Overall, these results highlight the effectiveness of combining pretrained generative priors with full-resolution pixel refinement, enabling high-fidelity restoration while retaining the computational efficiency of one-step inference.

\paragraph{Visualizations.}
Figures~\ref{fig:reloblur_teaser} and~\ref{fig:qualitative_four_examples} illustrate the challenge of recovering fine structures and accurate boundaries under complex motion blur. EVSSM, OSEDiff, DeblurDiff, and FideDiff leave residual blur around fine structures and boundaries. In contrast, PLID produces clearer boundaries while preserving finer textures and more coherent structures, better matching the ground truth. More visualizations are shown in the supplementary material.

\begin{table}[!t]
  \vspace*{-2pt}
  \centering
  \TableFont
  \setlength{\tabcolsep}{1pt}
  \setlength{\aboverulesep}{1pt}
  \setlength{\belowrulesep}{1pt}
  \renewcommand{\arraystretch}{1.3}
  \captionsetup{position=top,font=small,skip=3pt}
  \caption{Inference time (sec/image).}
  \label{tab:inference_time}

  \begin{tabular*}{\linewidth}{@{\extracolsep{\fill}}lrr@{\hspace{8pt}}lrr@{}}
    \toprule
    Method & GoPro & RealBlur-J & Method & GoPro & RealBlur-J \\
    \midrule
    Restormer & 1.14 & 0.64 & Diff-Plugin-s20 & 5.29 & 2.48 \\
    HI-Diff & 1.02 & 0.58 & OSEDiff-s1 & 0.32 & 0.19 \\
    AdaRevD & 1.09 & 0.66 & DeblurDiff-s50 & 19.34 & 15.40 \\
    EVSSM & 0.95 & 0.52 & FideDiff-s1 & 1.52 & 0.72 \\
    \midrule
    Baseline & 0.54 & 0.28 & + DSG & 0.59 & 0.33 \\
    + LPPR + FD & 0.58 & 0.31 & \textbf{PLID} & 0.64 & 0.36 \\
    \bottomrule
  \end{tabular*}
\end{table}

\paragraph{Inference time.}
Table~\ref{tab:inference_time} reports mean per-image latency under FideDiff's setup~\cite{liu2026fidediff} ($s$ denotes the number of inference steps for diffusion baselines). We measure PLID and DeblurDiff and retain the other reported timings after verifying close agreement. PLID takes 0.36 s on RealBlur-J and 0.64 s on GoPro, running faster than conventional Transformer-based methods and achieving approximately 2.0$\times$ and 2.4$\times$ speedups over FideDiff, respectively. DSG, LPPR, and FD add only 0.08 s and 0.10 s over the baseline. Although OSEDiff is faster, PLID achieves better fidelity and perceptual quality at low inference cost.

\begin{table*}[!t]
  \centering
  \TableFont
  \captionsetup{skip=4pt}
  \vspace{-12pt}\caption{Ablation of the proposed components (LPPR, DSG, and FD).}
  \label{tab:main_component_ablation}
  \begingroup
  \setlength{\tabcolsep}{2pt}
  \renewcommand{\arraystretch}{1.05}
  \begin{tabular*}{\textwidth}{@{\extracolsep{\fill}}ccc*{12}{r}@{}}
    \toprule
    \multirow{2}{*}{LPPR} & \multirow{2}{*}{DSG} & \multirow{2}{*}{FD}
    & \multicolumn{4}{c}{GoPro} & \multicolumn{4}{c}{RealBlur-J} & \multicolumn{4}{c}{ReLoBlur} \\
    \cmidrule(lr){4-7}\cmidrule(lr){8-11}\cmidrule(lr){12-15}
    & & & PSNR$\uparrow$ & SSIM$\uparrow$ & LPIPS$\downarrow$ & DISTS$\downarrow$
    & PSNR$\uparrow$ & SSIM$\uparrow$ & LPIPS$\downarrow$ & DISTS$\downarrow$
    & PSNR$\uparrow$ & SSIM$\uparrow$ & LPIPS$\downarrow$ & DISTS$\downarrow$ \\
    \midrule
    -- & -- & -- & 28.96 & 0.9145 & 0.0647 & 0.0539 & 29.35 & 0.8695 & 0.1043 & 0.0765 & 32.76 & 0.8975 & 0.1165 & \underline{0.0527} \\
    $\checkmark$ & -- & -- & 29.19 & 0.9223 & 0.0648 & 0.0504 & 29.42 & 0.8713 & 0.1033 & \underline{0.0758} & \underline{32.94} & \underline{0.9017} & \textbf{0.1127} & \textbf{0.0507} \\
    $\checkmark$ & $\checkmark$ & -- & \underline{30.06} & \underline{0.9355} & \underline{0.0568} & \textbf{0.0456} & \underline{29.64} & \underline{0.8819} & \underline{0.1012} & \textbf{0.0722} & 32.82 & 0.8980 & 0.1164 & 0.0545 \\
    $\checkmark$ & $\checkmark$ & $\checkmark$ & \textbf{30.22} & \textbf{0.9380} & \textbf{0.0562} & \underline{0.0498} & \textbf{29.74} & \textbf{0.8867} & \textbf{0.1005} & 0.0767 & \textbf{33.05} & \textbf{0.9057} & \underline{0.1151} & 0.0616 \\
    \bottomrule
  \end{tabular*}
  \endgroup

  \par\vspace{1pt}
  \captionsetup{skip=4pt,justification=centering,singlelinecheck=false}
  \noindent\begin{minipage}[t]{\columnwidth}
    \vspace{0pt}
  \centering
\caption{
Comparison of structural conditioning strategies.
}  
  \label{tab:prompt_comparison}
  \setlength{\tabcolsep}{1pt}
  \renewcommand{\arraystretch}{1.1}
  \begin{tabular*}{\linewidth}{@{\extracolsep{\fill}}llrrrr@{}}
  \toprule
  Dataset & Method & PSNR$\uparrow$ & SSIM$\uparrow$ & LPIPS$\downarrow$ & DISTS$\downarrow$ \\
  \midrule
  \multirow{3}{*}{RealBlur-J}
   & fixed prompt & 28.94 & 0.8216 & 0.1213 & 0.0987 \\
   & learnable embedding & \underline{29.35} & \underline{0.8695} & \underline{0.1043} & \underline{0.0765} \\
   & \textbf{DSG} & \textbf{29.61} & \textbf{0.8800} & \textbf{0.1000} & \textbf{0.0704} \\
  \midrule
  \multirow{3}{*}{RSBlur}
   & fixed prompt & 29.96 & {0.8796} & 0.2128 & 0.1559 \\
   & learnable embedding & \underline{31.32} & \underline{0.8825} & \underline{0.0933} & \textbf{0.0804} \\
   & \textbf{DSG} & \textbf{31.57} & \textbf{0.8868} & \textbf{0.0867} & \underline{0.0824} \\
  \bottomrule
  \end{tabular*}
  \end{minipage}\hfill
  \begin{minipage}[t]{\columnwidth}
    \vspace{0pt}
  \centering
  \captionsetup{skip=4pt,justification=centering,singlelinecheck=false}
  \caption{Latent-conditioning strategies for pixel refinement.}
  \label{tab:pixel_conditioning_ablation}
  \setlength{\tabcolsep}{1pt}
  \renewcommand{\arraystretch}{1.1}
  \begin{tabular*}{\linewidth}{@{\extracolsep{\fill}}llrrrr@{}}
    \toprule
    Dataset & Variant & PSNR$\uparrow$ & SSIM$\uparrow$ & LPIPS$\downarrow$ & DISTS$\downarrow$ \\
    \midrule
    \multirow{3}{*}{GoPro}
    & w/o Latent-to-Patch & 29.07 & 0.9200 & \textbf{0.0647} & 0.0522 \\
    & Direct Latent-to-Pixel & \underline{29.12} & \underline{0.9211} & \underline{0.0648} & \underline{0.0514} \\
    & \textbf{LPPR} & \textbf{29.19} & \textbf{0.9223} & \underline{0.0648} & \textbf{0.0504} \\
    \midrule
    \multirow{3}{*}{RSBlur}
    & w/o Latent-to-Patch & 31.36 & 0.8853 & 0.0930 & 0.0780 \\
    & Direct Latent-to-Pixel & \underline{31.39} & \underline{0.8866} & \underline{0.0926} & \textbf{0.0763} \\
    & \textbf{LPPR} & \textbf{31.42} & \textbf{0.8870} & \textbf{0.0918} & \underline{0.0766} \\
    \bottomrule
  \end{tabular*}
  \end{minipage}
  \vspace{-4pt}
\end{table*}

\subsection{Ablation Study}
\label{sec:ablation}

\paragraph{Effectiveness of individual components.}
Table~\ref{tab:main_component_ablation} evaluates component contributions by progressively adding LPPR, DSG, and FD to the baseline. LPPR consistently improves PSNR, SSIM, and DISTS across all three datasets, indicating that direct pixel-domain refinement improves both reconstruction fidelity and perceptual similarity. These gains suggest that access to the original observation helps recover spatial details that may be weakened during latent encoding. Adding DSG further improves all four metrics on GoPro and RealBlur-J, highlighting the benefits of image-specific semantic and structural guidance. FD additionally improves PSNR, SSIM, and LPIPS across all three datasets, demonstrating the value of decoder adaptation. The complete model improves both distortion-based and perceptual metrics over the baseline. These results demonstrate that latent restoration and pixel reconstruction address complementary limitations: DSG strengthens the restored latent representation, while LPPR and FD compensate for information loss and reconstruction errors in the pixel domain. Their combined effectiveness supports our central motivation that high-fidelity deblurring requires improvements in both the latent and pixel spaces. More ablations of components are in the supplementary material.

\begin{figure}[t]
\vspace*{2pt}
\centering
  \setlength{\tabcolsep}{1pt}
  \renewcommand{\arraystretch}{1.0}
  \begingroup
  \footnotesize
  \begin{tabular}{@{}*{4}{>{\centering\arraybackslash}m{\dimexpr(\columnwidth-6\tabcolsep)/4\relax}}@{}}
    \setlength{\unitlength}{\linewidth}\begin{picture}(1,0.743055556)
      \put(0,0){\includegraphics[width=\linewidth]{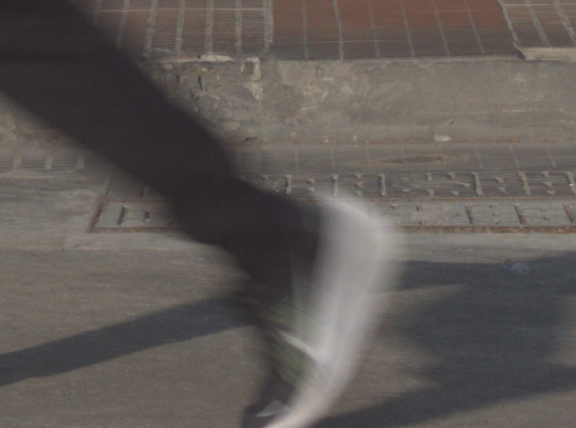}}
      \put(0.388888889,0.006944444){\color{red}\linethickness{0.65pt}\framebox(0.333333333,0.420138889){}}
    \end{picture} &
    \setlength{\unitlength}{\linewidth}\begin{picture}(1,0.743055556)
      \put(0,0){\includegraphics[width=\linewidth]{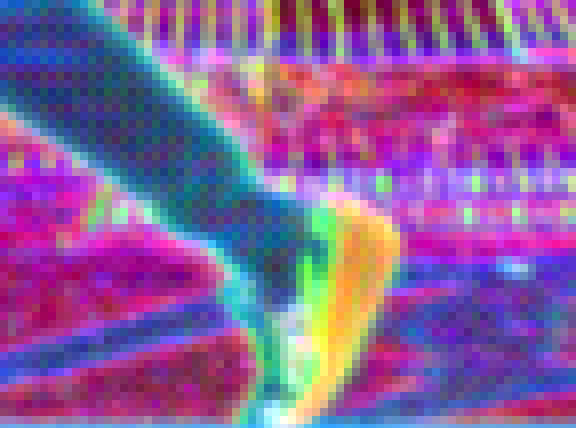}}
      \put(0.388888889,0.006944444){\color{red}\linethickness{0.65pt}\framebox(0.333333333,0.420138889){}}
    \end{picture} &
    \setlength{\unitlength}{\linewidth}\begin{picture}(1,0.743055556)
      \put(0,0){\includegraphics[width=\linewidth]{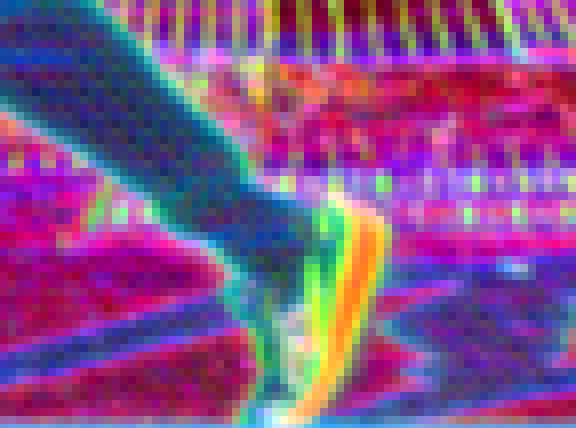}}
      \put(0.388888889,0.006944444){\color{red}\linethickness{0.65pt}\framebox(0.333333333,0.420138889){}}
    \end{picture} &
    \setlength{\unitlength}{\linewidth}\begin{picture}(1,0.743055556)
      \put(0,0){\includegraphics[width=\linewidth]{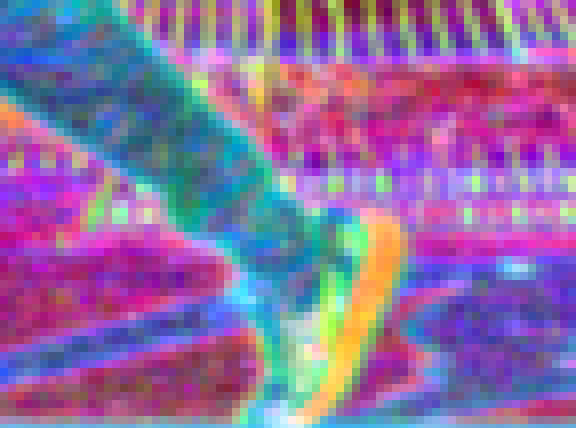}}
      \put(0.388888889,0.006944444){\color{red}\linethickness{0.65pt}\framebox(0.333333333,0.420138889){}}
    \end{picture} \\[2pt]
    \mbox{LQ: scene6\_05\_04} & w/o DSG & w DSG & HQ (PCA) \\
    \noalign{\vspace{1pt}}
    \includegraphics[width=\linewidth]{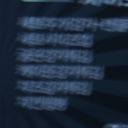} &
    \includegraphics[width=\linewidth]{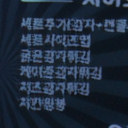} &
    \includegraphics[width=\linewidth]{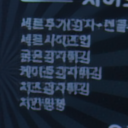} &
    \includegraphics[width=\linewidth]{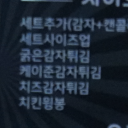} \\[2pt]
    \mbox{LQ: scene205-7} & w/o LPPR & w LPPR & HQ
  \end{tabular}\par
  \endgroup
  \captionsetup{skip=3pt,justification=justified,singlelinecheck=false}
  \caption{Visual ablations of DSG and LPPR. \textbf{Top (ReLoBlur):} PCA visualizations of the restored latent representation $\hat{z}_0$ without and with DSG, compared with the HQ reference. \textbf{Bottom (RealBlur-J):} Deblurring results on challenging fine-text regions without and with LPPR, alongside the HQ reference.}  \label{fig:visual_component_ablation}
  \vspace{-5.4pt}
\end{figure}

\vspace{-2pt}
\paragraph{DINO-based Structural Guidance.}
To assess DSG, Table~\ref{tab:prompt_comparison} compares three conditioning strategies: fixed prompts, learnable embeddings, and our DSG(More ablations in the supplementary). Learnable embeddings from~\cite{liu2026fidediff} outperform fixed prompts but do not explicitly encode image-specific structural cues. DSG improves PSNR, SSIM, and LPIPS on both benchmarks, while achieving the lowest DISTS on RealBlur-J. These improvements suggest that image-specific structural guidance is more effective than a shared learnable embedding for high-fidelity restoration. As illustrated in Figure~\ref{fig:visual_component_ablation} (top), the restored latent without DSG exhibits ambiguous boundaries and poorly defined local structures around the moving shoe. In contrast, incorporating DSG yields a more structurally coherent latent representation with clearer contours and better-preserved spatial relationships, providing a stronger foundation for subsequent pixel-level refinement.

\vspace{-2pt}
\paragraph{Patch-to-pixel conditioning.}
To assess patch-to-pixel conditioning, Table~\ref{tab:pixel_conditioning_ablation} compares three variants. \emph{w/o Latent-to-Patch} removes latent modulation from $\hat{z}_0$ on patch features, while \emph{Direct Latent-to-Pixel} bypasses patch context modulation and directly projects restored latent features onto the pixel grid. Our full LPPR retains the complete latent-to-patch-to-pixel pathway. Compared with both variants, LPPR consistently improves PSNR and SSIM across both benchmarks, achieving the lowest DISTS on GoPro and the lowest LPIPS on RSBlur. These results suggest that patch-level conditioning provides a useful intermediate representation for transferring restored latent structures to pixel-level refinement. As illustrated in Figure~\ref{fig:visual_component_ablation} (bottom), incorporating LPPR recovers more distinct character strokes and reduces local smearing around fine text structures. This supports our design of combining patch-level structural guidance with pixel-wise modulation for high-fidelity detail recovery.

\vspace{-2pt}
\section{Conclusion}
In this paper, we presented PLID, an efficient one-step diffusion framework for high-fidelity motion deblurring that combines latent structural restoration with full-resolution pixel refinement. Extensive experiments demonstrate strong distortion and perceptual fidelity with low inference latency. Beyond motion deblurring, our latent–pixel integration restoration framework offers a promising direction for extending pretrained generative models to a broader range of challenging low-level image restoration tasks.

\clearpage
\section*{Acknowledgements}
This paper uses the MC-Blur dataset (\url{https://github.com/HDCVLab/MC-Blur-Dataset}) and the ReLoBlur dataset (\url{https://leiali.github.io/ReLoBlur_homepage/}). The authors confirm that the use of these datasets in this work is limited to academic research purposes and has not involved any commercial activities.

\microtypesetup{activate=false}
{
    \small
    \bibliographystyle{ieeenat_fullname}
    \bibliography{main}
}

\end{document}